\documentclass[10pt,twocolumn,letterpaper]{article}

\usepackage[pagenumbers]{liteva}
\usepackage{amsmath,amssymb,mathtools}
\usepackage{booktabs,multirow}
\usepackage{graphicx}
\usepackage{xspace}
\usepackage{enumitem}
\usepackage{microtype}
\usepackage{array}
\usepackage{url}
\usepackage{pgfplots}
\pgfplotsset{compat=1.18}

\newcommand{\modelname}{LiteVA\xspace}

\AtEndPreamble{
  \crefname{table}{Table}{Tables}\Crefname{table}{Table}{Tables}
  \crefname{figure}{Figure}{Figures}\Crefname{figure}{Figure}{Figures}
  \crefname{section}{Section}{Sections}\Crefname{section}{Section}{Sections}
}

\newcommand{\SR}{\mathrm{SR}}
\newcommand{\R}{\mathbb{R}}
\newcommand{\norm}[1]{\left\lVert#1\right\rVert}

\definecolor{linkblue}{rgb}{0.21,0.49,0.74}
\usepackage[pagebackref,breaklinks,colorlinks,allcolors=linkblue]{hyperref}

\title{\modelname: A Compact Task-Conditioned Vision-Action Policy for
Real-Time Industrial Manipulation}

\author{Bo Zhan$^{1,2,\dagger,\ddagger}$, Junhao Tan$^{3,\dagger}$, Rouru Ruan$^{4}$,
Heshuai Li$^{3}$, Dongxu Zhou$^{1,2}$,\\
Liang Zhang$^{1,2}$, Zhijun Yang$^{1,2}$, Wenhai Hu$^{1,2}$, Weihao Yu$^{3,\ddagger}$\\[6pt]
$^{1}$Jack Technology \qquad $^{2}$Aitu Embodied Intelligence Technology\\[2pt]
$^{3}$Peking University \qquad $^{4}$New York University\\[4pt]
$^{\dagger}$Equal contribution. \quad $^{\ddagger}$Corresponding authors.\\
\texttt{zhanbo@chinajack.com}, \texttt{weihao@pku.edu.cn}\\[4pt]
Code: \url{https://github.com/aitu-tech/LiteVA}}

\begin{document}
\maketitle
\begin{abstract}
Generalist vision-language-action (VLA) models scale to billions of parameters
to support open-ended language grounding and cross-task transfer. In industrial
workcells, however, an upstream scheduler already specifies the task, so this
grounding is redundant and the controller only needs to map visual and
proprioceptive observations to actions. We present \modelname, a 9.54M-parameter
task-conditioned vision-action policy that replaces free-form language with a
canonical task ID and spends its capacity on perception and control. It couples
a pretrained ConvNeXt V2 Atto encoder with prefix mixture-of-transformers
fusion, flow-matching action chunks, and a learned proprioceptive source prior.
On a frozen 500-case RoboTwin 2.0 suite, \modelname reaches 78.5\% success, 48.2
percentage points above SmolVLA's 30.3\%, with 47$\times$ fewer parameters. The
advantage carries over to a physical workcell: on four real-world manipulation
tasks, \modelname succeeds in 67 of 100 trials, against 50 for SmolVLA. The
policy also fits an embedded budget: on a Jetson AGX Orin, a TensorRT build of
the simulated-task checkpoint generates a 50-action chunk in 14.2 ms end to end,
8$\times$ faster than SmolVLA's 113.9 ms and within the 33.3 ms period of a 30
Hz controller. These results position compact, task-conditioned policies as a
practical route to industrial manipulation.
\end{abstract}

\begin{figure*}[t]
\centering
\includegraphics[width=\textwidth]{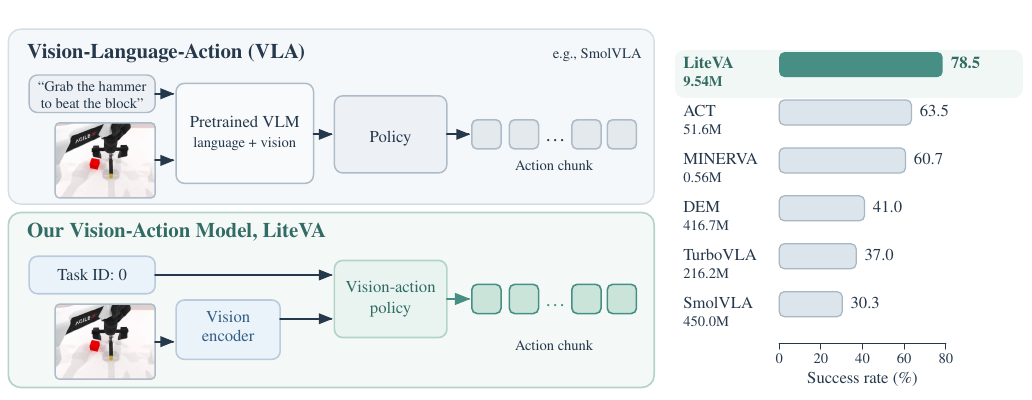}
\caption{\textbf{Overview.} Generalist VLAs pass a free-form instruction and
camera views through a large pretrained model; \modelname conditions on a discrete
task ID and runs a 9.54M-parameter policy. Bars show three-seed success on the
same 500 frozen scenes after the same 200k updates, with parameter counts under
each method; \modelname reaches 78.5\%, 48 points above SmolVLA and with
47$\times$ fewer parameters.}
\label{fig:teaser}
\end{figure*}
\section{Introduction}
\label{sec:intro}

The dominant strategy in vision-language-action (VLA) research is to scale the
model with its vision-language backbone, so that one policy can interpret
open-ended language, transfer across tasks, and generalize beyond its robot
training data~\cite{rt1,rt2,octo,openvla,pi0,pi05,grootn1}. Every inference
passes through that backbone, and the cost is visible: recent generalist
policies need on the order of 100 ms per inference~\cite{pi05,dem}, while
manipulation controllers run at 25--50 Hz~\cite{dem}. World-action models such
as GR-2~\cite{gr2} and WorldVLA~\cite{worldvla} add future prediction: they
generate future observations before decoding actions, and iterative video
denoising makes inference slower still. Action chunking hides part of this latency, but
it bounds how often the policy can replan, and a backbone of this size forces
the cell to host a GPU-class computer or depend on a network link.

Efficient variants reduce this cost. SmolVLA distills a generalist VLA to 450M
parameters~\cite{shukor2025smolvla}, TurboVLA replaces the language-model
pathway with lightweight text and vision encoders~\cite{turbovla}, and DEM
decouples vision and language encoders from a compact action head~\cite{dem}.
Fast-WAM applies the same idea to world models: it keeps video co-training
during training but removes future imagination at test time, and runs more than
four times faster than imagine-then-execute variants~\cite{fastwam}. These
systems remain generalist and language-conditioned, and the smallest of them
still carries hundreds of millions of parameters. They are designed for task
generalization rather than for a specific production setting, so a more focused
design can go further.

Such a design starts from what an industrial cell actually requires.
Its controller must generalize over the pose, appearance, and illumination
changes that the scheduler leaves to the robot; it must execute in real time on
a controller-sized computer; and it must succeed reliably at the assigned task.
The cell supplies the task through scheduling, recipe, or state-machine logic,
so the controller receives a known task ID and owns the physical execution. The
mismatch with generalist embodied AI~\cite{karcini2026robots} is therefore about
the kind of generalization required: a generalist VLA spends hundreds of
millions to billions of parameters on grounding that the scheduler already
provides (\cref{fig:teaser}), whereas the cell needs robustness to scene
variation within a fixed task. Once language is removed, the question is which
components still need capacity and how to organize them within a fixed budget.

\modelname answers this question with a 9.54M-parameter design that spends
capacity on perception and control and conditions on a learned task token. The three views stay as token
sequences instead of being reduced to one vector, and are fused with the action
tokens by prefix attention in a mixture of transformers. The visual encoder is
a pretrained ConvNeXt V2 Atto, which accounts for 3.39M of the parameters, and
the policy generates action chunks by flow matching from a
proprioceptive source prior. This organization matters at a fixed budget: it
matches a LeaP-style source with fewer parameters and objectives, and it
outperforms chunk-shared and Femto allocations (\cref{sec:capacity}).

We test this design on RoboTwin 2.0, which adds bimanual contact and three
camera views to tabletop manipulation. On a frozen manifest
of 500 task-scene pairs from five tasks, with 250 demonstrations and three
seeds, \modelname reaches 78.5\% $\pm$ 0.6\%, the highest among five baselines
spanning 0.56M to 450M parameters, and 48 points above SmolVLA with 47$\times$
fewer parameters.

The advantage also holds on a physical workcell. We train \modelname, SmolVLA,
and MINERVA~\cite{minerva}, a 0.54M task-ID policy, on 1,000 demonstrations covering four
real-world tasks: block stacking, fruit placement, bracket reorientation, and
cylinder insertion. \modelname succeeds in 67 of 100 trials, compared with 50
for SmolVLA and 28 for MINERVA. MINERVA is competitive in simulation, but its
from-scratch encoder does not carry over to the physical cell, whereas
pretrained vision does. The policy also fits an embedded budget: on a Jetson AGX Orin, a TensorRT build of the
simulated-task checkpoint generates a 50-action chunk in 14.2 ms end to end,
8$\times$ faster than SmolVLA.

Our contributions address these three requirements:
\begin{itemize}[leftmargin=*,itemsep=1pt,topsep=2pt]
    \item \modelname, a 9.54M-parameter task-conditioned vision-action policy
          that replaces free-form language with a task token and combines a
          pretrained ConvNeXt V2 Atto encoder, PrefixMoT fusion, flow-matching
          action chunks, and a proprioceptive source prior.
    \item Simulated and real-world results. On 500 frozen RoboTwin 2.0
          task-scene pairs, \modelname reaches 78.5\% $\pm$ 0.6\% over three
          seeds, 48 points above SmolVLA with 47$\times$ fewer parameters. On
          the robot, it succeeds in 67 of 100 trials, against 50 for SmolVLA.
    \item An embedded deployment profile. On a Jetson AGX Orin, a BF16
          TensorRT engine produces a 50-action chunk in 14.2 ms end to end,
          8$\times$ faster than SmolVLA's 113.9 ms and inside the 33.3 ms
          period of a 30 Hz control loop; at 15 W it takes 36.3 ms against
          482.9 ms for SmolVLA.
\end{itemize}
Together, they show that one compact task-conditioned policy can meet the scene
generalization, success, and real-time deployment requirements of an industrial
cell.

\section{Related Work}
\label{sec:related}
\subsection{Vision-language-action models}
Language-conditioned VLAs map instructions and observations to actions through a
large vision-language backbone. Autoregressive systems emit action tokens, while
later policies attach a flow-matching or diffusion action expert to a pretrained
VLM~\cite{rt1,rt2,octo,openvla,pi0,pi05,grootn1}. Both families spend most of
their computation on language grounding, which a fixed-task cell does not need.
World-action models condition on imagined future frames~\cite{gr2,worldvla}, and
Fast-WAM shows that test-time imagination can be removed while keeping video
co-training~\cite{fastwam}.

DEM and TurboVLA use separate vision and language encoders~\cite{dem,turbovla},
with NeoBERT and BERT providing text representations~\cite{neobert,bert}.
ReactVLA and DAM-VLA also target efficient action generation~\cite{reactvla,damvla}.

\subsection{Compact policies}
Lightweight
backbones, token caching, pruning, and distillation reduce model size or
inference computation~\cite{tinyvla,evo1,vlacache,specprune,shallowpi}, and
efficient transformer policies support multi-task imitation~\cite{baku}.
FAST compresses action sequences into tokens for autoregressive
VLAs~\cite{fast}. SmolVLA couples a compact VLM with a flow action expert and
trains only the action expert, keeping the VLM frozen~\cite{shukor2025smolvla}.

A concurrent design, MINERVA~\cite{minerva}, asks a different question: how few
parameters suffice for a fixed task set. It replaces language with a learned
task-ID embedding and reports 95.1\% on the four LIBERO suites with 0.54M
parameters. Its evidence is confined to simulated scenes. Each view is reduced
to keypoint features by spatial softmax, the state passes through an MLP, and
view features, state, and task embedding are concatenated into one conditioning
vector for a four-layer DiT head; the encoder is trained from scratch.
Permuting task IDs at inference collapses success from 96.75\% to 6.5\%, so much
of the benchmark score comes from selecting the right task partition, and
perturbations reduce it further, with lighting the most damaging. Whether these
scores transfer to a physical workcell is untested. In contrast, \modelname
trained without the task ID still exceeds every baseline (\cref{sec:results}),
so it does not rely on selecting a partition.

Our architecture differs: the three
views stay as $3\times49$ tokens and are fused with the action tokens through
prefix attention in a mixture of transformers, with a learned task token, a
per-step source prior, and a pretrained ConvNeXt V2 Atto encoder (3.39M of the
9.54M parameters). We benchmark bimanual RoboTwin tasks on held-out
scenes and train and evaluate the same policies on four physical tasks; task conditioning
is tested by training without the ID, and a from-scratch encoder isolates the
contribution of pretrained vision.

Related compact policies reach different capacity floors depending on task and
modality. PocketDP3 evaluates 0.53M and 1.73M point-cloud policies on RoboTwin
2.0~\cite{pocketdp3}, PredVLA trains 0.68M parameters on LIBERO with frozen
encoders~\cite{predvla}, and CoRP reaches 75.8\% clean success on the full
50-task RoboTwin suite with 48.9M parameters~\cite{corp}. MINERVA's sweep at one
million parameters finds a flat band when vision takes 50--80\% of the budget
and recommends shrinking the action head. In our case, the opposite holds: the
Femto configuration moves capacity from the action head to a larger vision
backbone and degrades performance on the same scenes. A larger visual encoder
does not compensate for a smaller action head here (see the supplementary
material for details).

\subsection{Action chunking}
Action chunking predicts multiple future controls per query. Manipulation data
are multimodal, in that several trajectories can reach the same goal, so
generative heads are used instead of direct regression: ACT samples from a
conditional variational decoder, Diffusion Policy iteratively denoises an action
sequence, and flow matching learns a velocity field between a data distribution
and a source distribution~\cite{act,diffusionpolicy,flowmatching}. One-step
variants reduce the number of sampling passes~\cite{meanflow}, and real-time
strategies coordinate chunked execution with inference latency~\cite{realtimechunk}.

\subsection{Source priors}
Generative action models often initialize sampling from a fixed isotropic
Gaussian. LeaP conditions the source on proprioception and predicts a mean and
variance with auxiliary objectives~\cite{leap}. Our branch keeps the
proprioceptive conditioning but uses a per-step mean with fixed variance, which
removes the variance head and the auxiliary losses; an ablation supports this
simplified parameterization, and a standard Gaussian source still leaves the
policy ahead of every baseline.

\section{Task Setup}
\label{sec:problem} Let
$\mathcal{T}=\{1,\ldots,5\}$ denote a set of known tasks selected from the clean
dataset of RoboTwin 2.0~\cite{robotwin2}. An upstream scheduler selects the task
$z\in\mathcal{T}$, and the policy is conditioned on $z$, three RGB observations
$o_t^{1:3}$, and proprioceptive states $s_{t-K:t}$; it predicts an action chunk
$a_{t:t+H-1}\in\R^{H\times d_a}$. Here $K$ is the maximum state-history lag, so
the observed window contains $K+1$ frames; $H$ is the action horizon and $d_a$
the action dimension. In simulation, we use $K=4$, $H=50$, and $d_a=14$, with
each state $s_t\in\R^{14}$; the real-world setting is described in Sec.~\ref{sec:real_setup}.

The task ID conditions the policy on the task context and carries no object
pose, scene appearance, or trajectory information. The policy must therefore
infer the scene-specific action mapping from observations and proprioception,
and $z$ only separates the five task-specific action distributions; its effect
is quantified in Sec.~\ref{sec:results}. The target generalization is across held-out
object pose, contact geometry, and execution state within the selected task. Free-form instruction parsing, open-vocabulary
grounding, scene-dependent relations, unseen tasks, and new embodiments are
outside this problem definition.

For task $k$, let $\mathcal{S}_k$ be the frozen evaluation scene set and
$y_i\in\{0,1\}$ indicate simulator success. We report task-level success and the
macro-average
\begin{equation}
    \widehat{\SR}_k = \frac{1}{|\mathcal{S}_k|}\sum_{i\in\mathcal{S}_k}y_i,
    \qquad
    \widehat{\SR}_{\mathrm{macro}}=\frac{1}{|\mathcal{T}|}\sum_{k\in\mathcal{T}}\widehat{\SR}_k.
\end{equation}
All primary methods use the same frozen manifest of 100 scenes per task. The
three \modelname seeds are evaluated on the same 500 task-scene pairs; seed
variability and scene-level uncertainty are distinct quantities.

\section{Method: Compact Task-Conditioned Vision-Action Policy}
\label{sec:method}
\subsection{Overview}
\begin{figure}[t]
\centering
\includegraphics[width=\columnwidth]{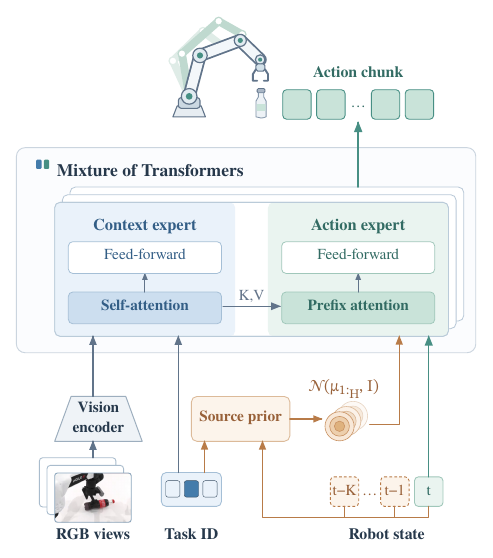}
\caption{\textbf{\modelname architecture.} Three RGB views and a discrete task ID
form the context, which attends only to itself. The current state and the
sampled source condition the action expert, whose tokens attend to the context,
the current state, and their own action stream. The source prior conditions on
the state window $s_{t-K:t}$ of $K+1$ states; only the current state reaches the
action expert. The prior predicts a per-step mean $\mu_{1:H}\in\R^{H\times d_a}$
over the horizon with shared covariance $I$.}
\label{fig:framework}
\end{figure}

\modelname maps multi-view observations,
robot state, and a known task ID to a distribution over action chunks
(Fig.~\ref{fig:framework}). The
current observations are encoded once per query, and the context is reused
across flow-integration steps. A proprioceptive branch predicts the source mean.
The action expert refines a sample from this source with Euler integration; after $E$ actions the
controller replans.

\subsection{Context expert}
Each RGB view passes through a shared,
fine-tuned ConvNeXt V2 Atto encoder~\cite{convnextv2} initialized from a
pretrained checkpoint. Its feature map is projected to width $d$ and pooled to a
grid, and view and spatial embeddings are added before normalization and
dropout, giving $N_v$ tokens across the views. These tokens are concatenated
with a learned task token for the selected task.

Let $V(o_t)\in\R^{N_v\times d}$ denote the visual tokens and $e(z)\in\R^{1\times
d}$ the task token. The context sequence is
\begin{equation}
    c_t = [V(o_t);e(z)].
\end{equation}
PrefixMoT encodes this sequence and caches its keys and values.

\subsection{PrefixMoT action expert}
PrefixMoT is a mixture of transformers built on prefix attention: the context
and action streams use separate projections and interact only through attention. Prefix
attention is masked attention with the context as an immutable prefix, so
context tokens attend only to themselves while action tokens attend to the
context, the state tokens, and the other action tokens. Because the prefix never
attends to the action stream, its keys and values are computed once per observation
and reused at every flow step. The current proprioceptive state is encoded by
the action-expert layers; history states, when used, are routed only to the
source prior.

For a chunk $x_\tau\in\R^{H\times d_a}$ at flow time $\tau$, the action expert
forms one token per step as
\begin{equation}
    h^0 = \mathrm{LN}(W_a x_\tau+b_a+p_{1:H}),
\end{equation}
where $W_a\in\R^{d\times d_a}$ and $p_{1:H}$ is a learned position embedding,
so $h^0\in\R^{H\times d}$; the superscript $0$ marks the input to the first
action layer. Flow time $\tau$ is projected separately and supplied through
AdaLN-Zero in the action layers. The state cache is computed once and does not
depend on flow time.

\subsection{Proprioceptive source}
Like LeaP~\cite{leap}, the source prior conditions the initial sample on
proprioception. It receives the task ID and an optional state window
$s_{t-K:t}$: with $K=0$ only the current state is used. Each state contributes
two learned tokens, and a two-layer MLP predicts a Gaussian mean for every
future step,
\begin{equation}
    \mu_{1:H}=\mu_\theta(s_{t-K:t},z)\in\R^{H\times d_a}.
\end{equation}
Row $\mu_h$ is the source mean at future step $h$ over all action coordinates.
The source is drawn by the reparameterization trick,
\begin{equation}
    x_1=\mu_{1:H}+\sigma\epsilon,\qquad \epsilon\sim\mathcal{N}(0,I),
\end{equation}
with fixed $\sigma=1$ and $\epsilon$ of shape $H\times d_a$.

A chunk-level prior condenses the chunk into one mean and leaves its time
profile to the action expert. A per-step prior predicts a trajectory that the
expert then refines. We use a per-step mean; the ablation in
Sec.~\ref{sec:capacity} shows that a chunk-shared mean degrades success. We fix
$\sigma=1$ and omit the Gaussian NLL used to train a learned variance and the
projection MLPs used by the alignment loss.
Training adds a weighted
center-L1 term,
\begin{equation}
    \mathcal{L}=\mathcal{L}_{\mathrm{flow}}+\lambda_{\mathrm{center}}
    \norm{\mu_\theta-a}_{1}.
\end{equation}

\subsection{Flow matching}
For a normalized demonstration chunk $a$, a unit-Gaussian sample $\epsilon$, and
predicted source mean $\mu$, the sampled source is $x_1=\mu+\epsilon$. At flow
time $\tau\in[0,1]$, training constructs
\begin{equation}
    x_\tau=(1-\tau)a+\tau x_1,
    \qquad v^\star=x_1-a.
\end{equation}
The action expert predicts velocity $v_\theta(x_\tau,\tau,c_t,s_t,z)$ and
minimizes the mean absolute velocity error
\begin{equation}
    \mathcal{L}_{\mathrm{flow}}
    = \norm{v_\theta(x_\tau,\tau,c_t,s_t,z)-v^\star}_1 .
\end{equation}
Flow time is sampled from a Beta distribution~\cite{pi0}. At inference,
$x_1$ is integrated from $\tau=1$ to $\tau=0$ with ten uniform Euler steps.

\section{Experimental Protocol}
\label{sec:protocol}
\subsection{Benchmark}
We use five tasks from the clean dataset of RoboTwin
2.0~\cite{robotwin2}: \texttt{adjust\_bottle}, \texttt{beat\_block\_hammer},
\texttt{place\_empty\_cup}, \texttt{click\_bell}, and \texttt{turn\_switch},
referred to below as Bottle, Hammer, Cup, Bell, and Switch. Training uses 250 demonstrations (50 per
task), 200,000 updates, and three seeds. Closed-loop evaluation runs on a
frozen manifest of 100 scenes per task (500 task-scene pairs), with success
measured over complete rollouts. Paired comparisons use two-sided exact
McNemar tests on scene outcomes; the supplementary
material reports them and lists the task identifiers, scene manifest, and evaluation settings.

\subsection{Simulated baselines and ablations}
We train five baselines on the same demonstrations and evaluate them on the
same manifest, retaining the official architecture, optimizer, action
representation, and inference setting of each baseline.
ACT~\cite{act} and SmolVLA~\cite{shukor2025smolvla} use the
LeRobot~\cite{cadene2024lerobot} implementations, and SmolVLA receives
scene-matched natural-language instructions generated reproducibly. MINERVA~\cite{minerva}
is conditioned on a learned task-ID embedding and executes 8-step chunks;
TurboVLA~\cite{turbovla} and DEM~\cite{dem} are
language-conditioned and execute 50-step chunks. DEM is the exception: its recommended recipe
performed poorly on these tasks (see the supplementary material), so we also trained
it with a 50-step horizon and report its best of three trained configurations.
Because architectures and training recipes differ, these are comparisons
between complete systems.

The ablation crosses the presence of the task ID with the use of the learned
source prior. An additional variant shortens the prior's state window to one
frame. Variants without the prior use a standard Gaussian source.

\subsection{Real-world experimental setup}
\label{sec:real_setup}
\begin{figure*}[t]
\centering
\small

\newcommand{\realpanelwidth}{\dimexpr(\textwidth-28pt)/4\relax}

\newcommand{\realrowlabel}[1]{
  \rotatebox{90}{\includegraphics{fig/real_world/#1_label.pdf}}}

\newcommand{\realpanel}[1]{
  \includegraphics[width=\linewidth,keepaspectratio]{fig/real_world/#1}}
\begin{tabular}{@{}>{\centering\arraybackslash}m{10pt}@{\hspace{6pt}}*{3}{>{\centering\arraybackslash}m{\realpanelwidth}@{\hspace{4pt}}}>{\centering\arraybackslash}m{\realpanelwidth}@{}}
& \textbf{(a) Block stacking} & \textbf{(b) Fruit placement} & \textbf{(c) Bracket reorientation} & \textbf{(d) Cylinder insertion}\\[3pt]
\realrowlabel{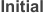} &
\realpanel{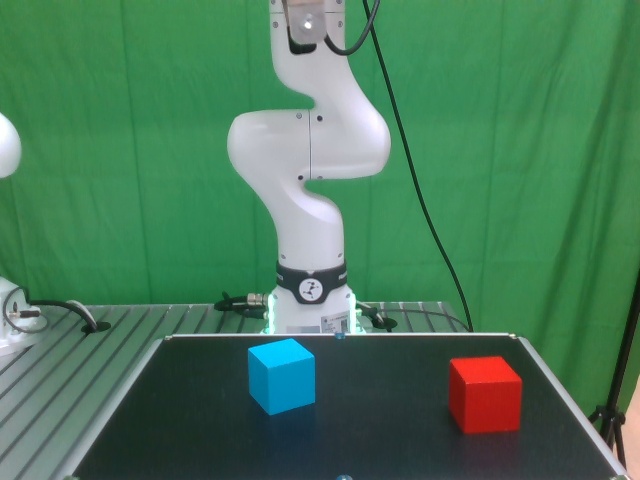} &
\realpanel{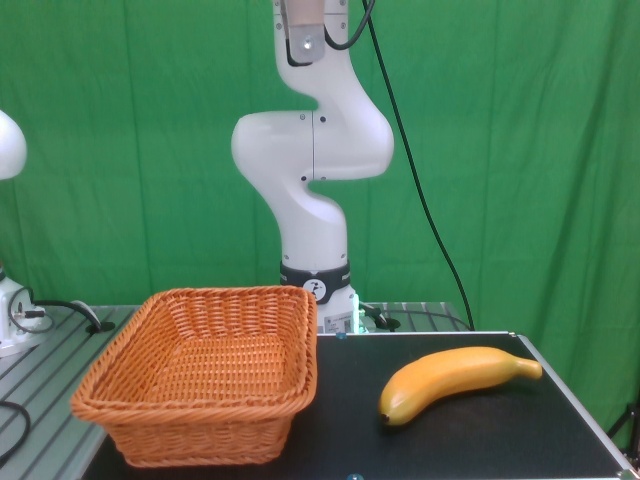} &
\realpanel{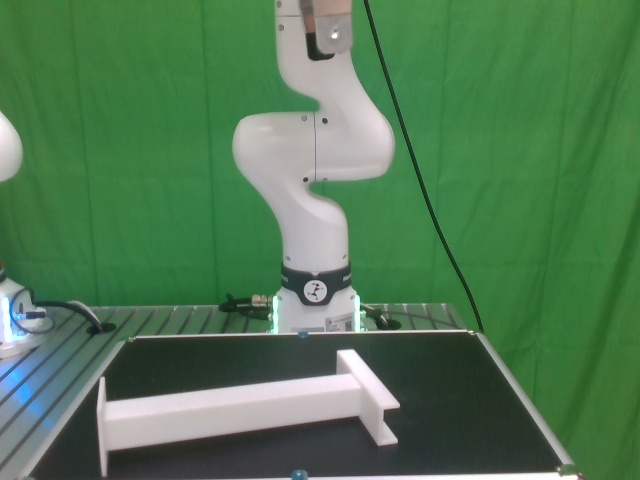} &
\realpanel{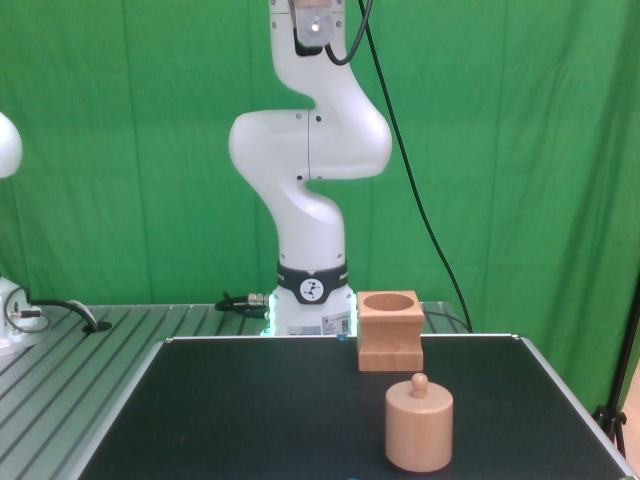}\\[4pt]
\realrowlabel{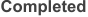} &
\realpanel{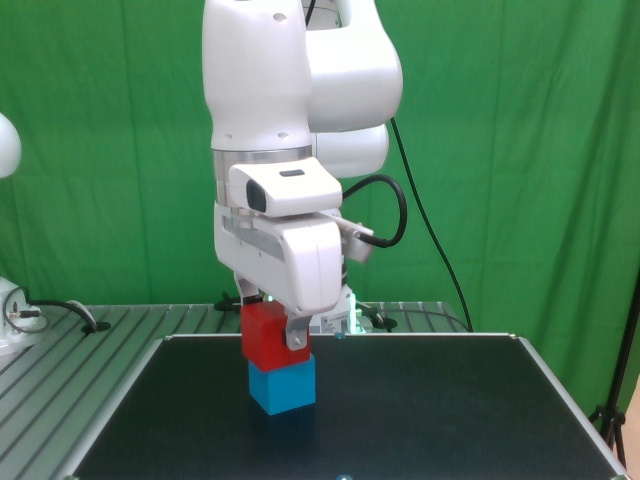} &
\realpanel{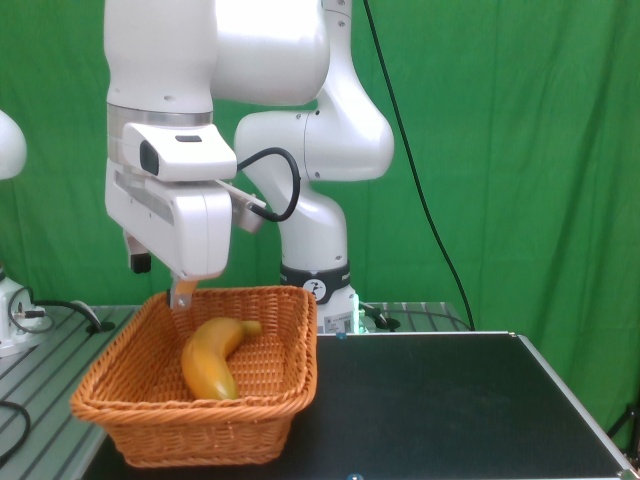} &
\realpanel{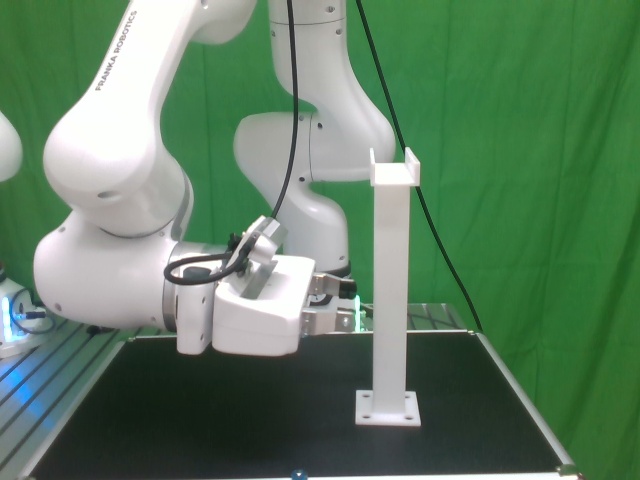} &
\realpanel{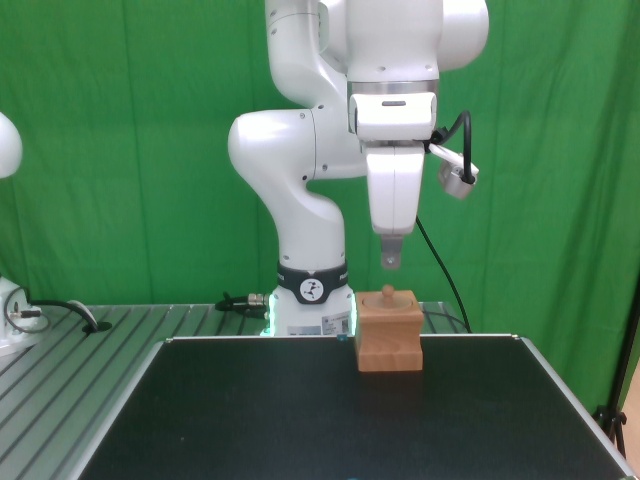}
\end{tabular}
\caption{\textbf{Four real-world manipulation tasks.} Initial and completed
states from one training demonstration per task, shown through the front
camera. The goals are to (a) stack the red block on the blue block, (b) place
the fruit in the basket, (c) stand the bracket on one end plate and release
it, and (d) insert the cylinder into the circular holder.}
\label{fig:real_tasks}
\end{figure*}

We evaluate \modelname, SmolVLA, and MINERVA on four real-world manipulation
tasks using a Franka FR3 robot equipped with a front-facing camera and a
wrist-mounted camera. The tasks involve stacking a red block on a blue
block, placing fruit in a basket, reorienting a bracket from horizontal
to upright, and inserting a cylinder into a circular holder
(\cref{fig:real_tasks}). All three models are trained for 100,000 updates on
our self-collected dataset of 1,000 demonstrations, with 400 for fruit
placement and 200 for each of the other tasks.

All three policies use both camera views and 8D states and actions. The state
contains seven joint angles and gripper width; the action contains seven
absolute joint targets and a binary gripper command.
SmolVLA receives the dataset's task descriptions as language instructions;
\modelname and MINERVA use task IDs. MINERVA runs its official configuration.
The supplementary material gives the exact instructions and deployment settings.

The success-rate evaluation uses 25 trials per task,
totaling 100 trials per model. Initial conditions, reset procedures, and
success criteria are matched across models. A trial is successful only if
the robot completes the entire task without physical assistance within
90\,s. A timeout, a Franka protective stop, a collision that knocks an object
substantially away from its initial placement, or grasping the wrong object
counts as a failure. Failed trials are included in the reported success
rates and are not rerun.

\section{Results}
\label{sec:results}
\subsection{Main comparison}
\Cref{tab:main} reports the three-seed evaluation. With 9.54M parameters,
\modelname reaches 78.5\% success, the highest entry in
the table and 5--47$\times$ smaller than the four largest baselines. We report success-rate differences descriptively and provide
checkpoint-specific paired comparisons in the supplementary material.

\begin{table*}[t]
\centering
\caption{Closed-loop success rates (\%) on the frozen 500-case RoboTwin 2.0
manifest. All entries share the 250 demonstrations, the update budget, the 500
scenes, and three training seeds; task columns are the mean $\pm$ sample SD of
the per-seed success rate (100 episodes per seed), and Overall that of the
per-seed 500-case rate. Params counts the weights used at inference. Cond. is the
conditioning channel: language, task ID, or none.}
\label{tab:main}
\footnotesize
\setlength{\tabcolsep}{4pt}
\begin{tabular}{lrccccccc}
\toprule
Method & Params & Cond. & Bottle & Hammer & Cup & Bell & Switch & Overall\\
\midrule
SmolVLA & 450.0M & language & $83.0\pm2.6$ & $14.7\pm2.5$ & $4.3\pm1.2$ & $31.7\pm4.2$ & $18.0\pm2.0$ & $30.3\pm1.6$\\
TurboVLA & 216.2M & language & $53.3\pm2.5$ & $42.7\pm7.8$ & $10.7\pm8.0$ & $47.3\pm7.8$ & $31.0\pm6.1$ & $37.0\pm2.4$\\
DEM & 416.7M & language & $56.0\pm36.6$ & $26.0\pm22.9$ & $3.0\pm3.0$ & $82.3\pm17.0$ & $37.7\pm8.5$ & $41.0\pm17.0$\\
MINERVA & 0.56M & task-ID & $95.3\pm0.6$ & $63.0\pm2.6$ & $3.3\pm4.2$ & $92.3\pm4.5$ & $49.7\pm3.1$ & $60.7\pm1.8$\\
ACT & 51.6M & -- & $98.7\pm0.6$ & $83.0\pm7.5$ & $6.0\pm6.0$ & $89.0\pm3.5$ & $41.0\pm2.6$ & $63.5\pm0.8$\\
\midrule
Ours & 9.54M & task-ID & $\mathbf{99.3\pm0.6}$ & $\mathbf{86.3\pm6.4}$ & $\mathbf{56.3\pm1.5}$ & $\mathbf{98.3\pm2.9}$ & $\mathbf{52.0\pm3.5}$ & $\mathbf{78.5\pm0.6}$\\
\bottomrule
\end{tabular}
\end{table*}

Against ACT (63.5\%), the overall gap is 15.0 points. Without the task
ID a \modelname variant reaches 74.5\%, and without both ID and prior
74.3\%, so the margin does not rest on the task label. SmolVLA reaches
30.3\% with scene-matched instructions. The mismatch between
SmolVLA's single-arm pretraining and the bimanual benchmark may contribute to
its lower success rate. The margin is widest on Cup, the hardest task:
\modelname reaches 56.3\%, while every baseline stays between 3.0\% and 10.7\%.

TurboVLA reaches 37.0\%, 41.5 points below \modelname, and DEM reaches
41.0\% in its best of three configurations. MINERVA is the smallest model and
the only other task-ID policy; it reaches 60.7\%, 17.8 points below \modelname, and the gap
concentrates in Cup, where it reaches 3.3\% against 56.3\%; elsewhere it trails
by 2.3--23.3 points. Checkpoint sweeps from 50k to 200k show no baseline overfitting: ACT and
\modelname improve through 200k, SmolVLA saturates by 50k, and MINERVA,
TurboVLA, and DEM rise or plateau without a significant late drop
(see the supplementary material). Execution length matters for contact: success falls to
40.6--63.8\% below $E=40$, whereas $E=40$ and $E=50$ are indistinguishable
(see the supplementary material).

\subsection{Task conditioning and source prior}
\Cref{tab:ablation} crosses task conditioning with the learned source prior and
varies the state window the prior reads. With conditioning, the learned source
raises mean success from 71.5\% to 78.5\%, and all three seed-matched
comparisons favor it (see the supplementary material). Without task
conditioning, the two variants achieve similar mean success rates of 74.5\%
and 74.3\%. At the five-frame window the task ID adds 4.0 points, from 74.5\% to
78.5\%. The observed benefit of the source prior is concentrated in the
task-conditioned setting.

\begin{table}[t]
\centering
\caption{Controlled comparison of task conditioning, source prior, and state
window on the same 500 scenes and three seeds. Task columns are three-seed means
over the same 100 scenes per task; B, H, C, Be, and Sw are Bottle, Hammer, Cup,
Bell, and Switch. ID indicates whether the task token is present; Prior is the
state window of the learned source, with ``none'' using a standard Gaussian
source.}
\label{tab:ablation}
\footnotesize
\setlength{\tabcolsep}{3pt}
\resizebox{\columnwidth}{!}{
\begin{tabular}{llccccc|c|c}
\toprule
ID & Prior & B & H & C & Be & Sw & SR (\%) & Params\\
\midrule
yes & 5 frame & $\mathbf{99.3}$ & 86.3 & 56.3 & $\mathbf{98.3}$ & $\mathbf{52.0}$ & $\mathbf{78.5\pm0.6}$ & 9.54M\\
yes & 1 frame & 98.3 & 88.7 & $\mathbf{60.0}$ & 94.3 & 48.0 & $77.9\pm2.5$ & 9.15M\\
yes & none & 99.0 & 76.0 & 57.0 & 89.3 & 36.0 & $71.5\pm1.0$ & 8.82M\\
no & 5 frame & $\mathbf{99.3}$ & 86.7 & 47.0 & 89.7 & 49.7 & $74.5\pm3.6$ & 9.49M\\
no & none & 98.7 & $\mathbf{89.0}$ & 49.0 & 88.7 & 46.3 & $74.3\pm3.4$ & 8.82M\\
\bottomrule
\end{tabular}}
\end{table}

The single-frame variant reaches 77.9\% $\pm$ 2.5, 0.6 points below
the primary configuration. The learned source retains a 6.4-point advantage over the
Gaussian source with this single-frame window. The five-frame prior uses a
short state history and has the smaller seed-to-seed spread in this family
(SD 0.6 against 2.5).

\subsection{Capacity allocation}
\label{sec:capacity}
Two controls locate where the 9.54M parameters go. \Cref{tab:scratch} compares
the primary configuration with the same policy trained from a randomly
initialized encoder, alongside MINERVA, which is also trained from scratch. The
scratch policy reaches 65.3\%, 13.2 points below the pretrained model
and 4.6 points above MINERVA's 60.7\%. Pretrained visual
representations therefore supply a large part of the accuracy, while the
architecture remains competitive without them. Configuration details for the
scratch runs are in the supplementary material.

\Cref{tab:vision} reallocates the same budget. A chunk-shared source mean costs
7.0 points and a Femto backbone with one fewer layer costs 7.8, whereas the
LeaP parameterization matches the per-step mean with a learned variance and two
auxiliary objectives. A wider Atto reference sits 2.6 points below the primary.
The per-step source is therefore the lighter design at the same accuracy. Together
the two controls show that pretrained visual capacity is the main contributor,
and that among the remaining choices the per-step source is the most efficient. Per-task and parameter counts are in the supplementary material.

\begin{table}[t]
\centering
\caption{Vision pretraining. The primary policy is compared with the same
architecture trained from a randomly initialized encoder, and with MINERVA,
which is also trained from scratch.}
\label{tab:scratch}
\small
\setlength{\tabcolsep}{0pt}
\begin{tabular*}{\columnwidth}{@{\extracolsep{\fill}}lcccccc@{}}
\toprule
Vision & B & H & C & Be & Sw & SR (\%)\\
\midrule
Pretrained & 99.3 & 86.3 & 56.3 & 98.3 & 52.0 & $78.5\pm0.6$\\
From scratch & 98.7 & 91.0 & 0.0 & 100.0 & 37.0 & $65.3\pm1.3$\\
MINERVA & 95.3 & 63.0 & 3.3 & 92.3 & 49.7 & $60.7\pm1.8$\\
\bottomrule
\end{tabular*}
\end{table}

\begin{table}[t]
\centering
\caption{Parameter allocation at about 10M parameters. The primary per-step
source is compared with a chunk-shared source, the LeaP parameterization, and
a Femto backbone.}
\label{tab:vision}
\small
\setlength{\tabcolsep}{0pt}
\begin{tabular*}{\columnwidth}{@{\extracolsep{\fill}}lc@{}}
\toprule
Configuration & SR (\%)\\
\midrule
Per-step source (primary) & \textbf{79.2}\\
Chunk-shared source & 72.2\\
LeaP source & 78.2\\
Femto backbone & 71.4\\
\bottomrule
\end{tabular*}
\end{table}

\subsection{Cost and deployment}
\Cref{tab:cost} reports training cost and peak inference memory on one NVIDIA
L20. A 200k-update \modelname run takes 4.0 GPU-hours, the lowest among the
compared systems, and achieves the highest ratio of success rate to training
GPU-hours. Peak memory is 0.07 GiB at batch one, within an embedded budget.
Deployment latency is measured on the Jetson below: the ten-step sampler is the
main inference cost, and one-step objectives such as MeanFlow~\cite{meanflow}
could remove nine of the ten passes, as DEM illustrates; we leave that
adaptation to future work.

\begin{table}[t]
\centering
\caption{Training cost and peak inference memory on one NVIDIA L20. Training is
200k updates at batch 32, as single-card GPU-hours. SR/GPU-h divides the
three-seed mean SR by that budget, and Peak is the batch-one inference memory.}
\label{tab:cost}
\footnotesize
\setlength{\tabcolsep}{4pt}
\begin{tabular}{lccc}
\toprule
Method & Train (GPU-h) & Peak (GiB) & SR/GPU-h\\
\midrule
Ours & \textbf{4.0} & 0.07 & \textbf{19.6}\\
MINERVA & 4.5 & \textbf{0.03} & 13.5\\
ACT & 5.3 & 0.26 & 12.0\\
TurboVLA & 21.2 & 1.04 & 1.7\\
SmolVLA & 22.2 & 0.91 & 1.4\\
DEM & 34.6 & 1.60 & 1.2\\
\bottomrule
\end{tabular}
\end{table}

\begin{table}[t]
\centering
\caption{Edge latency on a Jetson AGX Orin in ms for the same 50-action chunk at
batch one, in the MAXN and 15 W power modes. Values are end to end, in FP32
eager for PyTorch and in BF16 for TensorRT.}
\label{tab:edge}
\small
\setlength{\tabcolsep}{0pt}
\begin{tabular*}{\columnwidth}{@{\extracolsep{\fill}}llcc@{}}
\toprule
Policy & Path & MAXN & 15 W\\
\midrule
\modelname & PyTorch FP32 & 141.5 & 155.9\\
\modelname & TensorRT BF16 & \textbf{14.2} & \textbf{36.3}\\
SmolVLA & PyTorch FP32 & 986.0 & 2551\\
SmolVLA & TensorRT BF16 & 113.9 & 482.9\\
\bottomrule
\end{tabular*}
\end{table}

The simulated-task checkpoint runs on a Jetson AGX Orin through the same
adapter (\cref{tab:edge}). Eager PyTorch takes 141.5 ms per chunk; exporting
the sampling loop to
ONNX and compiling it with TensorRT reduces the forward pass to 7.7 ms in
BF16, and the end-to-end chunk to 14.2 ms at MAXN, inside the 33.3 ms period of
a 30 Hz loop. At 15 W the same engine takes 36.3 ms, where one query still
covers a 50-step chunk.

Under the same protocol, SmolVLA takes 986.0 ms per chunk in eager FP32 and
113.9 ms in BF16 TensorRT. The gap between the two policies widens
from 7.0$\times$ to 8.0$\times$ after compilation, and at 15 W their engines
take 482.9 ms and 36.3 ms (13.3$\times$). Both policies execute chunks, so
latency sets the shortest replanning interval and the hardware class rather
than feasibility: a \modelname query finishes within one 30 Hz control period
at MAXN and two at 15 W, whereas a SmolVLA query spans 4 and 15 periods. BF16 action
error is 0.39\% for \modelname and 1.66\% for SmolVLA (see the supplementary material for details).

\subsection{Real-world results}
\label{sec:real_results}
\Cref{tab:real_world} reports the four-task real-world evaluation. \modelname
succeeds in 67 of 100 trials, against 50 for SmolVLA and 28 for MINERVA, and it
is the most accurate policy on every task, with gains of 12 to 24 points over
SmolVLA. MINERVA performs worst of the three: its encoder is trained from
scratch, so appearance and illumination invariance must come from the 1,000 real
demonstrations alone, whereas pretrained vision supplies it to \modelname. Consistent accuracy across
tasks, not only on average, is the relevant measure for a workcell.

Cylinder insertion is the only task that requires sub-centimeter alignment, and
all three models have low success rates. Both SmolVLA and \modelname can grasp
the cylinder and move it near the holder, but struggle to insert it into the
similarly sized opening.

\begin{table}[t]
\centering
\caption{Real-world success rates, with successes/trials in parentheses. All
three methods are evaluated over 25 trials per task under the protocol in
\cref{sec:real_setup}. Overall is the rate over 100 trials per model, equivalent
to the mean of the four task rates.}
\label{tab:real_world}
\small
\setlength{\tabcolsep}{0pt}
\begin{tabular*}{\columnwidth}{@{\extracolsep{\fill}}lccc@{}}
\toprule
Task & MINERVA (\%) & SmolVLA (\%) & \modelname (\%)\\
\midrule
Block stacking & 16 (4/25) & 60 (15/25) & \textbf{76 (19/25)}\\
Fruit placement & 36 (9/25) & 72 (18/25) & \textbf{96 (24/25)}\\
Bracket reorientation & 60 (15/25) & 68 (17/25) & \textbf{80 (20/25)}\\
Cylinder insertion & 0 (0/25) & 0 (0/25) & \textbf{16 (4/25)}\\
\midrule
Overall & 28 (28/100) & 50 (50/100) & \textbf{67 (67/100)}\\
\bottomrule
\end{tabular*}
\end{table}

\section{Discussion}
\label{sec:discussion}
Industrial cells impose three requirements on a learned controller. It must
generalize over the pose, appearance, and illumination changes that the
scheduler leaves to the robot; it must execute in real time on embedded
hardware; and it must succeed reliably at the assigned task. Generalist VLAs
address the first with scale, which works against the second, and compact
policies address the second by shrinking capacity, which can cost the first and
the third. \modelname targets the intersection of all three.

\modelname keeps the components that its task type needs---pretrained vision
for appearance, task conditioning for identity, a source prior for action
initialization, and a chunked flow head for contact---and removes language
grounding. Where MINERVA asks how small a policy can be, we ask where the
capacity should sit. The ablation shows that the learned source improves success
only when the task ID is present; without the ID, the two source variants
perform alike. The label therefore conditions the source prior rather than
contributing on its own. This matches the design: the prior receives $z$ and
predicts a task-specific mean trajectory, so the ID enters the policy mainly
through the source of the flow. The task ID thus matters first as an interface.
It makes the language pathway dispensable, and the accuracy comes from how the
freed budget is spent on vision, fusion, and the action head.

The capacity studies point to pretrained vision. In simulation, the same
architecture still outperforms MINERVA, which is also trained from scratch, and
a pretrained encoder raises accuracy further. Its contribution is concentrated
in two tasks: without pretraining, Cup falls from 56.3\% to 0.0\% and Switch
from 52.0\% to 37.0\%, while the other three tasks stay within five points.
Reallocating the budget does not
substitute for it: a chunk-shared source and a larger backbone with a smaller
action head both degrade performance, while the per-step source matches the
heavier LeaP parameterization.

The evaluation supports this design in simulation and in real-world tasks.
\modelname achieves the highest success rate among the evaluated systems on the
frozen simulated tasks, with a large margin over language-conditioned baselines
at a fraction of their parameters. The comparison includes the efficient
variants that motivate this direction: SmolVLA, TurboVLA, and DEM are
language-conditioned and larger, yet \modelname is smaller and more accurate
than all three in simulation, and it also leads SmolVLA in real-world tasks. The
margin is widest on the hardest task, where precise placement limits every
baseline but leaves \modelname well ahead. MINERVA, which is competitive in
simulation, transfers poorly to the physical cell. SmolVLA moves in the
opposite direction: it is the weakest system in simulation and the second
strongest on the robot, where the single-arm setup may be closer to its
pretraining data than the bimanual simulated embodiment. Both shifts are
consistent with pretraining mattering more when the demonstrations must cover
real appearance variation, and \modelname is the only system that ranks first
in both settings. \modelname pairs pretrained
vision with a token-level architecture that already outperforms MINERVA in
simulation without pretraining, and the pretrained encoder supplies the
robustness the real cell requires.

The policy is also deployable. Training takes 4 GPU-hours on one L20, and a
TensorRT BF16 engine runs the ten-step sampler in 14.2 ms per 50-action chunk
on a Jetson AGX Orin, inside the 33.3 ms period of a 30 Hz loop and
8$\times$ faster than SmolVLA; at 15 W it takes 36.3 ms against 482.9 ms.

Because the context and action streams are separate experts and a full
training run costs a few GPU-hours, additional sensing experts such as tactile or
force feedback can be added and retrained per workcell. The same real-time
budget makes the policy a practical low-level executor beneath a planning agent,
which we leave to future work together with the contact-rich extension.

\section{Conclusion}
\label{sec:conclusion} Across five simulated and four real-world tasks,
\modelname attains the highest success rate among the
evaluated systems, ahead of baselines up to 47$\times$ its size, and it leads on
every individual task in both settings. A task ID replaces the language pathway, and pretrained
vision, token-level fusion, and a per-step source prior carry the accuracy at
this size. At 9.54M parameters it runs a
50-action chunk on a Jetson AGX Orin within the period of a 30 Hz controller,
meeting the accuracy, real-time, and deployment requirements in one policy. Compact, task-conditioned policies are therefore a practical option for
structured industrial manipulation, where the scheduler already knows the task.

\section*{LLM Usage Statement}
We used Claude Code, Codex, and Devin for code and text editing; the authors verified
all results and take full responsibility for them.

\section*{Acknowledgments}
This research was supported in part with Cloud TPUs from Google's TPU Research Cloud (TRC).

{\small
\bibliographystyle{ieeenat_fullname}
\bibliography{main}
}

\clearpage
\maketitlesupplementary
\appendix

\section{Primary model configuration}
\label{app:config}
\begin{table}[ht]
\centering
\caption{Primary simulation configuration of \modelname, used in the frozen-manifest
benchmark.}
\label{tab:config}
\small
\resizebox{\linewidth}{!}{
\begin{tabular}{p{0.40\linewidth}p{0.55\linewidth}}
\toprule
Field & Value\\
\midrule
Visual backbone & ConvNeXt V2 Atto, pretrained and fine-tuned\\
Visual parameter count & 3.39M\\
Views / tokens per view & 3 / 49 ($7\times7$)\\
Input resolution & $224\times224$\\
Model width & $d=192$\\
MoT depth / heads & 5 / 6\\
MoT FFN width & 768\\
Dropout (vision / MoT) & 0.1 / 0.1\\
State dimension / tokens & 14 / 2\\
State window & 5 frames ($K=4$)\\
Action dim. / horizon & 14 / 50\\
Time conditioning & AdaLN-Zero\\
Source prior & per-step mean; 2-layer MLP, width 256; $\sigma=1$\\
Center-L1 weight & 0.1\\
Flow steps / time law & 10 / Beta$(1.5,1.0)$ on $[0.001,1]$\\
Optimizer & AdamW, weight decay $10^{-4}$\\
LR schedule & constant\\
Head LR & $5\times10^{-5}$\\
Backbone LR & $10^{-5}$\\
LR warmup & linear, 1,000 updates\\
Backbone freeze & first 5,000 updates\\
Gradient clipping & global norm 1.5\\
Normalization & state/action: 99th-percentile bounds; RGB: ImageNet\\
Training precision & BF16 mixed precision\\
Training budget & 200k updates, batch 32, seeds 42/43/44\\
Total parameters & 9.54M\\
\bottomrule
\end{tabular}}
\end{table}

Training uses 250 demonstrations (50 per task; 30,098 frames at 15 Hz) of three
RGB views and 14-dimensional state and action vectors. Images are resized to
$224\times224$ and normalized with ImageNet statistics. The optimizer is fused
AdamW; the 1,000-update LR warmup is a linear ramp, and the 5,000-update
backbone warmup freezes the vision backbone.

\section{Parameter allocation at 10M}
\label{app:vision}
Four configurations use a similar parameter budget at seed 42 on the frozen
500-case manifest, with 100 episodes per task at $E=50$ (\cref{tab:app_vision}). All use the per-step source
prior except the chunk-shared arms, and the LeaP arm also predicts a
log-variance and trains with its NLL and alignment terms.

\begin{table}[ht]
\centering
\caption{Parameter allocation of \modelname at about 10M (seed 42, 100 episodes per task,
$E=50$). Source is the prior parameterization and Vision the encoder; B, H, C,
Be, and Sw are Bottle, Hammer, Cup, Bell, and Switch, as successes out of 100.
Success is the rate (\%) over 500 episodes.}
\label{tab:app_vision}
\footnotesize
\setlength{\tabcolsep}{1.9pt}
\begin{tabular}{lccccccccc}
\toprule
Arm & Params & Source & Vision & B & H & C & Be & Sw & Success\\
\midrule
primary & 9.54M & per-step & Atto & 99 & 91 & 56 & 100 & 50 & 79.2\\
chunk-shared & 9.36M & chunk $\mu$ & Atto & 98 & 82 & 31 & 97 & 53 & 72.2\\
LeaP & 9.79M & chunk $\mu,\sigma$ & Atto & 98 & 82 & 61 & 100 & 50 & 78.2\\
Femto & 9.90M & per-step & Femto & 100 & 86 & 32 & 97 & 42 & 71.4\\
\bottomrule
\end{tabular}
\end{table}

Against the primary arm, paired discordant counts are 27/62 for the chunk-shared
mean ($p=2.7\times10^{-4}$), 40/45 for LeaP ($p=0.665$), and 28/67 for Femto
($p=7.8\times10^{-5}$), where the first count favors the arm. The chunk-shared
mean loses 7.0 points, mostly in Cup (31 versus 56). The LeaP parameterization
recovers Cup (61 versus 31, $p=6.0\times10^{-7}$) and reaches a similar observed
overall rate to the per-step mean with 0.25M more parameters and the extra NLL
and alignment objectives. The Femto arm loses 7.8 points, again mostly in Cup (32 versus 56), and has one
fewer layer. A matched four-layer swap on 10 scenes per task at $E=30$ gives
Femto 37/50 and Atto 35/50 ($p=0.727$). At about 10M parameters the same budget
spans 71.4--79.2\%, so the vision and action shares matter as much as the total.
Each configuration uses one training seed, so the paired comparisons are
conditional on these checkpoints and do not capture training-seed variability.

At a fixed budget, a wider, shallower stack ($d=256$, four layers, FFN 512,
10.08M) reaches 76.6\% at seed 42, 2.6 points below the primary arm's 79.2\%,
with the gap concentrated in Cup (37 versus 56 successes). The direction
suggests that width buys less than depth at this scale, but the arm also changes
depth, FFN width, and gradient clipping, so this is a clue rather than a
controlled comparison.

\subsection{Vision pretraining}
Training the full policy without pretraining isolates the encoder's
contribution. \Cref{tab:app_scratch} reports the primary configuration and three
scratch variants: direct resize without crop augmentation, and crop-augmented
training at two backbone learning rates. All rows use 9.54M parameters, the same
data, and 200k updates. The crop enlarges the $224\times224$ target by 8\% on
each side to a $260\times260$ canvas; training draws a random $224\times224$
window and evaluation uses the centered window, retaining 86.2\% of the linear
extent and 74.3\% of the area. It is purely spatial, with no photometric
augmentation.

\begin{table}[ht]
\centering
\caption{Vision pretraining on the full \modelname policy (three seeds, 100
episodes per task per seed, $E=50$). The pretrained row is the primary
configuration; scratch rows use a randomly initialized encoder, and crop rows
train with an 8\% margin random crop and evaluate with a center crop. B, H, C, Be, and Sw
are Bottle, Hammer, Cup, Bell, and Switch, as mean successes over three seeds;
Success is mean $\pm$ sample SD over seeds.}
\label{tab:app_scratch}
\footnotesize
\setlength{\tabcolsep}{2.5pt}
\begin{tabular}{lcccccc}
\toprule
Vision & B & H & C & Be & Sw & Success\\
\midrule
Pretrained & 99.3 & 86.3 & 56.3 & 98.3 & 52.0 & $78.5\pm0.6$\\
Scratch, no crop & 98.0 & 85.0 & 0.0 & 83.7 & 27.0 & $58.7\pm1.2$\\
Scratch, crop, $5\times10^{-5}$ & 99.3 & 91.0 & 0.0 & 100.0 & 31.3 & $64.3\pm1.1$\\
Scratch, crop, $10^{-4}$ & 98.7 & 91.0 & 0.0 & 100.0 & 37.0 & $65.3\pm1.3$\\
\bottomrule
\end{tabular}
\end{table}

The best scratch variant, with crop augmentation and a $10^{-4}$ backbone
learning rate, reaches 65.3\% $\pm$ 1.3, 13.2 points below the pretrained model.
Crop augmentation adds 5.6 points at $5\times10^{-5}$ (58.7 to 64.3) and raising
the rate to $10^{-4}$ adds 1.0 more, so tuning recovers 6.6 of the 19.8-point gap
and pretrained weights supply the remaining 13.2. Our no-crop scratch run
(58.7\% $\pm$ 1.2) is comparable to MINERVA (60.7\% $\pm$ 1.8), a from-scratch
CNN trained with cropping, and the crop-augmented run exceeds it at 65.3\%.
The failure is concentrated in Cup: every scratch run scores 0/100 there
against 56.3 for the pretrained encoder, while the other tasks lose far less
and partly recover with crop augmentation. The precision-critical task therefore
depends on pretrained visual representations; augmentation and learning-rate
tuning do not compensate.

\section{Evaluation and paired comparisons}
The manifest contains 100 scene seeds per task (500 task-scene pairs per
checkpoint). The three checkpoints share one configuration and differ only in
training seed; aggregate successes are 396, 391, and 390 of 500, and pairwise
McNemar tests do not separate them ($p\ge0.56$).

Against seed-matched ACT, \modelname wins 296 of the 368 discordant scene-seed
pairs, with exact McNemar $p\le2.0\times10^{-11}$ in every seed. The no-ID,
no-prior variant still wins 250 of 338 ($p\le2.2\times10^{-5}$), so the margin
does not depend on the task ID or the prior. ACT seed 43 has two rollout errors
counted as failures.

Pooled over seeds, TurboVLA and MINERVA lose 663/41 and 349/83 discordant pairs;
MINERVA's per-seed counts are 123/25, 122/30, and 104/28. Scenes recur across
seeds, so pooled counts are descriptive.

Within the ablation, the learned source beats the Gaussian prior 189/84 under
task conditioning ($p\le0.002$ in every seed), whereas the five- and single-frame
priors differ only 126/117 (17/5 on Bell). The $d=256$ reference ($p=0.198$)
and SmolVLA's 50k-to-200k pair (23/20, $p=0.76$) show no detected difference.

Execution length is the strongest non-architectural factor: against $E=50$,
$E=10$, 20, and 30 lose 5/198, 16/116, and 23/100 discordant pairs
($p\le1.2\times10^{-12}$), $E=40$ is indistinguishable (24/18, $p=0.44$), and
the Hammer break from $E=30$ to $E=40$ is 0/77.

The ordering therefore survives without the task ID or the prior, and the
external baselines trail by wide margins. The ablation gain belongs to the
task-conditioned source, and execution length, not training budget, dominates
the remaining variation.

\begin{table}[ht]
\centering
\caption{Execution-length study (seed 42, one 200k-update checkpoint, the frozen
500-case manifest). B, H, C, Be, and Sw are Bottle, Hammer, Cup, Bell, and
Switch, as successes out of 100; SR is the rate over 500 episodes.}
\label{tab:exec_supp}
\small
\setlength{\tabcolsep}{4pt}
\begin{tabular}{lccccc|c}
\toprule
$E$ & B & H & C & Be & Sw & SR (\%)\\
\midrule
10 & 94 & 5 & 17 & 65 & 22 & 40.6\\
20 & 98 & 6 & 54 & 95 & 43 & 59.2\\
30 & 98 & 16 & 59 & 100 & 46 & 63.8\\
40 & 98 & 93 & 59 & 100 & 52 & 80.4\\
50 & 99 & 91 & 56 & 100 & 50 & 79.2\\
\bottomrule
\end{tabular}
\end{table}

\section{Execution examples}
\subsection{Simulation}
\begin{figure*}[t]
\centering
\includegraphics[width=\textwidth]{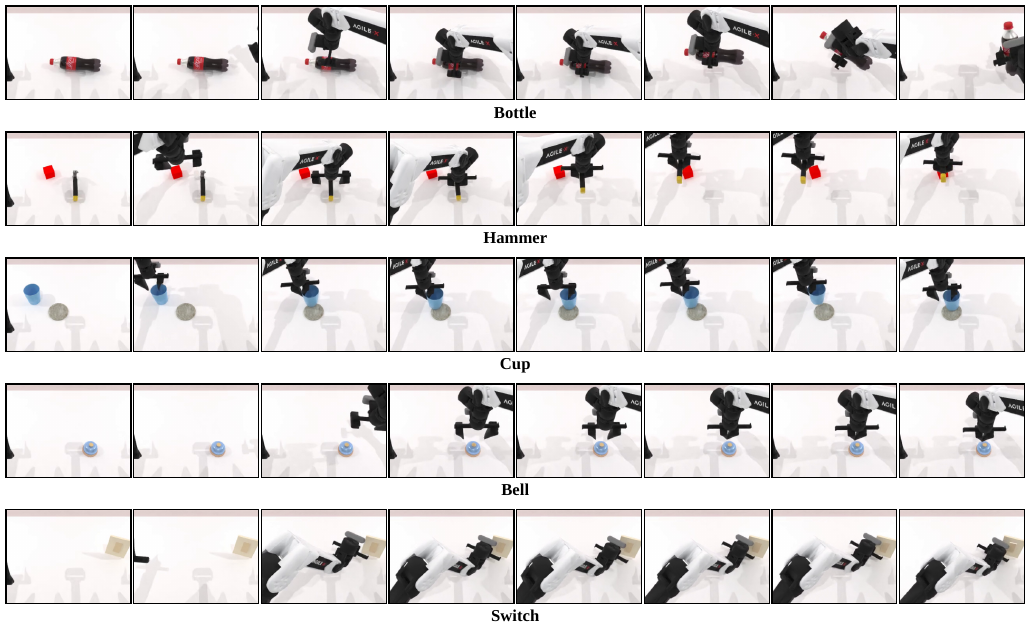}
\caption{Simulated execution examples on the five RoboTwin tasks.}
\label{fig:exec_strips}
\end{figure*}

\Cref{fig:exec_strips} shows eight frames per task from the seed-42,
200k-update checkpoint at $E=50$. All five episodes succeed.

\subsection{Real world}
\begin{figure*}[t]
\centering
\includegraphics[width=\textwidth]{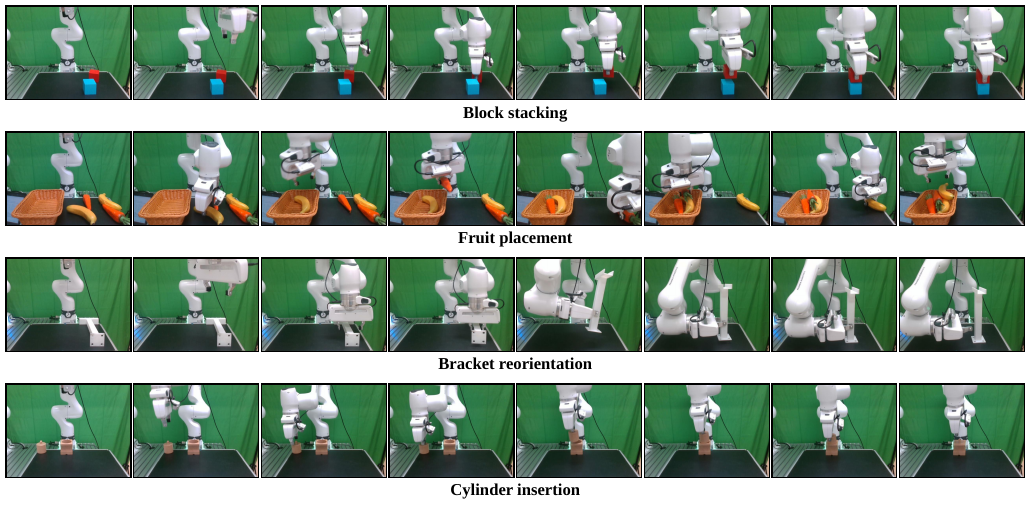}
\caption{Real-world task demonstrations on the four Franka tasks.}
\label{fig:real_strips}
\end{figure*}

\Cref{fig:real_strips} shows eight frames from one real-robot episode per task
on the Franka workcell, illustrating the four tasks and their initial and final
object configurations.

\section{Baseline implementation}
We train every baseline on the same 250 demonstrations with its official
architecture and inference settings. ACT uses a constant learning rate of $10^{-5}$. SmolVLA
fine-tunes only its action expert with a warmup and cosine schedule and receives
scene-matched natural-language instructions. MINERVA keeps the architecture and
hyperparameters of its paper; its 0.56M parameters differ from the 0.54M LIBERO
model only through the input and output dimensions. All methods are evaluated in BF16 mixed precision. TurboVLA and DEM execute 50-step chunks.

\subsection{DEM configuration}
\label{app:dem}
DEM's recipe is defined on RoboCasa with a 16-step horizon and 8-step
execution; on our 50-step horizon its launcher defaults reach 19.7\%. The
optimization recipe documented in its repository (256 px, policy LR $10^{-4}$,
vision LR $5\times10^{-5}$, cosine schedule, dispersive weight 0.25) reaches
41.0\% $\pm$ 17.0 at $H=50$, with seeds spanning 22.6--56.2\%, and 9.9\% at
$H=16$ with 16-step execution (5.9\% at 8 steps). The $H=50$ recipe is the
strongest DEM configuration and is the one reported in the main paper; Cup
stays at 0--6\% across all configurations, so recipe choice does not remove
DEM's deficit there.
Under the same latency protocol, the 224 px configuration takes 17.2 ms per full
call and the 256 px recipe 18.2 ms.

\subsection{Real-world configurations}
\label{app:real_config}
The Franka policies use front and wrist RGB views from Intel RealSense D435i
cameras, 8D states (seven joint angles and gripper width), and 8D actions (seven
absolute joint targets and a binary gripper command). The real-world LiteVA has
9.46M parameters and MINERVA 0.54M. SmolVLA receives the instructions in
\cref{tab:real_prompts}, whereas LiteVA and MINERVA receive the corresponding
task IDs.

\begin{table}[t]
\centering
\caption{Language instructions used by SmolVLA in the real-world evaluation,
retained verbatim from the dataset.}
\label{tab:real_prompts}
\small
\begin{tabular}{@{}p{0.29\columnwidth}p{0.65\columnwidth}@{}}
\toprule
Task & Instruction\\
\midrule
Block stacking & Place the red block on top of the blue block.\\
Fruit placement & Put the produce in the basket.\\
Bracket reorientation & Turn the white plastic bracket upside down.\\
Cylinder insertion & Insert the cylindrical object into the circular holder.\\
\bottomrule
\end{tabular}
\end{table}

SmolVLA and LiteVA predict 50 actions on a 30 Hz grid and replan
asynchronously: each new prediction replaces the unconsumed remainder of the
previous chunk, so the robot keeps executing while the next chunk is computed.
MINERVA predicts 16 action tokens at offsets $[-1,\ldots,14]$; discarding the
historical token leaves 15 current and future actions at offsets $[0,\ldots,14]$.
It executes each chunk serially and waits for the robot to settle before
acquiring new observations. MINERVA is trained from scratch for 100,000 updates
in the real-world setting, and the final checkpoint is reported.

\section{Training-budget sweeps}
\label{app:sweep} We evaluate four checkpoints per model on
the same 500 scenes (\cref{tab:sweep}). Each model uses one training seed, so
these sweeps describe within-run changes. MINERVA executes 8-step chunks and
TurboVLA's early checkpoints use EMA weights. MINERVA and TurboVLA improve from
50k to 200k and DEM peaks at 150k; SmolVLA stays between 30.2\% and 31.2\%,
so its published recipe is at its ceiling on 250 demonstrations.

\begin{table}[ht]
\centering
\caption{Closed-loop success against training budget on the same 500 scenes.
Each row is one checkpoint; task columns give successes out of 100 episodes and
SR the resulting rate over 500. Seeds: 44 for ACT, SmolVLA, and \modelname; 42 for
MINERVA, TurboVLA, and DEM. DEM uses its $H=50$ recipe (\cref{app:dem}); its
rows use the seed-42 run.}
\label{tab:sweep}
\footnotesize
\setlength{\tabcolsep}{3.5pt}
\renewcommand{\arraystretch}{0.95}
\begin{tabular}{lrcccccr}
\toprule
Model & Step & Bottle & Hammer & Cup & Bell & Switch & SR (\%)\\
\midrule
\modelname & 50k & 99 & 73 & 32 & 98 & 56 & 71.6\\
 & 100k & 99 & 85 & 21 & 99 & 63 & 73.4\\
 & 150k & 99 & 81 & 45 & 99 & 59 & 76.6\\
 & 200k & 100 & 79 & 55 & 100 & 56 & 78.0\\
\midrule
ACT & 50k & 98 & 68 & 0 & 19 & 38 & 44.6\\
 & 100k & 98 & 67 & 1 & 66 & 39 & 54.2\\
 & 150k & 99 & 86 & 0 & 82 & 42 & 61.8\\
 & 200k & 99 & 91 & 0 & 85 & 39 & 62.8\\
\midrule
MINERVA & 50k & 97 & 53 & 2 & 82 & 47 & 56.2\\
 & 100k & 92 & 59 & 0 & 90 & 48 & 57.8\\
 & 150k & 96 & 65 & 0 & 88 & 40 & 57.8\\
 & 200k & 95 & 64 & 0 & 92 & 47 & 59.6\\
\midrule
TurboVLA & 50k & 42 & 2 & 6 & 25 & 21 & 19.2\\
 & 100k & 51 & 20 & 4 & 20 & 27 & 24.4\\
 & 150k & 53 & 36 & 8 & 37 & 25 & 31.8\\
 & 200k & 56 & 34 & 19 & 41 & 28 & 35.6\\
\midrule
DEM & 50k & 1 & 4 & 0 & 89 & 91 & 37.0\\
 & 100k & 34 & 20 & 3 & 77 & 58 & 38.4\\
 & 150k & 67 & 20 & 5 & 93 & 49 & 46.8\\
 & 200k & 59 & 31 & 6 & 81 & 44 & 44.2\\
\midrule
SmolVLA & 50k & 82 & 18 & 5 & 39 & 12 & 31.2\\
 & 100k & 84 & 14 & 5 & 34 & 14 & 30.2\\
 & 150k & 83 & 16 & 8 & 32 & 15 & 30.8\\
 & 200k & 85 & 12 & 5 & 33 & 18 & 30.6\\
\bottomrule
\end{tabular}
\end{table}

The task columns show where each model improves. LiteVA reaches 98--100
successes on Bottle and Bell from 50k and gains later on Hammer and Cup, while
Switch stays within 56--63. ACT and MINERVA improve on Bell and Hammer but stay
at 0--2 on Cup throughout; DEM trades Switch for Bottle as training proceeds,
and TurboVLA gains Hammer and Bell. SmolVLA moves by at most six successes per
task. LiteVA leads at every checkpoint and no baseline closes the gap by 200k,
so the common budget does not favor LiteVA; DEM's 150k and 200k checkpoints are
indistinguishable ($p=0.25$), and its per-task peaks fall at different steps.

\section{Edge deployment}
\label{app:edge} Edge measurements use the seed-42, 200k-update checkpoint
and the same adapter as the L20 benchmark: batch one, a synthetic observation
(three $240\times320$ 8-bit views and a 14-dimensional state), ten warmup calls,
50 repetitions, and a CUDA synchronize around each call. The board is a Jetson
AGX Orin developer kit with 64 GB of unified memory, running JetPack 6.2.1
(Ubuntu 22.04) with CUDA 12.6, cuDNN 9.3, TensorRT 10.3, and the aarch64 PyTorch
2.8 wheel. Power modes are MAXN and 15 W (GPU capped at 408 MHz). Numerical
agreement uses 100 real frames, 20 per task, preprocessed by the training
pipeline; only the resulting tensors are transferred to the board.

\textbf{L20 latency across methods.} \Cref{tab:l20latency} reports the
batch-one latency of every compared method on the same L20. Latency follows the
number of sampling steps and the executed chunk length rather than the parameter
count: ten-step SmolVLA is the slowest entry, while one-step DEM and MINERVA are
among the fastest.

\begin{table}[ht]
\centering
\caption{Batch-one p50 inference latency on one NVIDIA L20 for one action chunk,
preprocessing and postprocessing included, in each method's evaluation dtype.
ms/step divides the chunk latency by the executed chunk length (8 for
MINERVA, 50 otherwise).}
\label{tab:l20latency}
\footnotesize
\setlength{\tabcolsep}{4pt}
\begin{tabular}{lccc}
\toprule
Method & Chunk & ms/chunk & ms/step\\
\midrule
\modelname & 50 & 35.7 & 0.71\\
MINERVA & 8 & 7.7 & 0.96\\
ACT & 50 & 14.5 & 0.29\\
TurboVLA & 50 & 26.4 & 0.53\\
SmolVLA & 50 & 209.9 & 4.20\\
DEM & 50 & 18.2 & 0.36\\
\bottomrule
\end{tabular}
\end{table}

\begin{table}[ht]
\centering
\caption{Per-segment latency of \modelname in ms for one 50-action chunk at
batch one. Fwd.\ is the forward pass, Pre.\ preprocessing, and Peak peak memory
in GiB. Chunk values are p50; the board's value is the median of three runs.}
\label{tab:edgelatency}
\footnotesize
\setlength{\tabcolsep}{3.5pt}
\begin{tabular}{llccccc}
\toprule
Device & Prec. & Chunk & p90 & Fwd. & Pre. & Peak\\
\midrule
L20 & FP32 & 35.7 & 36.6 & 31.2 & 4.60 & 0.066\\
AGX Orin & FP32 & 141.5 & 155.0 & 135.1 & 6.45 & 0.067\\
AGX Orin & BF16 & 162.7 & 163.7 & 157.1 & 6.56 & 0.069\\
\bottomrule
\end{tabular}
\end{table}

The board's chunk latency is 3.96$\times$ that of the L20: 4.3$\times$ on the forward pass and
1.4$\times$ on CPU preprocessing. BF16 is 15\% slower than FP32 on the board, as
on the L20.

\textbf{Action agreement.} The board's chunk differs from the L20 chunk for the
same checkpoint, observation, and noise seed by MSE $6.3\times10^{-11}$ over the
100 frames and at most $1.9\times10^{-4}$ per coordinate, against a mean action
magnitude of 0.456, consistent with floating-point differences between execution
platforms.

\textbf{TensorRT.} The sampling loop is exported as one ONNX graph with the
context encoded once and the ten flow steps unrolled (7{,}558 nodes, 38 MB,
opset 17). ONNX agrees with PyTorch to MSE $4.1\times10^{-14}$ on synthetic
input and to 0.0017\% RMS over the 100 frames.

\begin{table}[ht]
\centering
\caption{Forward-pass latency of the TensorRT engines of \modelname on the
board, chunk p50 in ms in each power mode over 100 real frames; board
preprocessing (6.45 ms) is excluded. ms/step divides the MAXN chunk by 50; Error
is the mean relative RMS difference from the board's PyTorch FP32 chunk
(\cref{tab:edgelatency}); Valid counts frames with finite output.}
\label{tab:trt}
\footnotesize
\setlength{\tabcolsep}{2.5pt}
\begin{tabular}{lccccc}
\toprule
Path & MAXN & 15 W & ms/step & Valid & Error (\%)\\
\midrule
TensorRT FP32 & 13.48 & 58.10 & 0.270 & 100/100 & 0.0012\\
TensorRT TF32 & 10.22 & 44.84 & 0.204 & 100/100 & 0.0087\\
TensorRT BF16 & 7.70 & 29.80 & 0.154 & 100/100 & 0.394\\
TensorRT FP16 & 6.79 & 27.79 & 0.136 & 98/100 & 0.057\\
\bottomrule
\end{tabular}
\end{table}

TensorRT FP32 reduces forward-pass latency by 10.0$\times$ relative to eager
FP32. TF32 provides a further 1.32$\times$ speedup; relative to TF32, BF16 and
FP16 provide speedups of 1.33$\times$ and 1.51$\times$, respectively. Engines build
in 62--229 s and occupy 29.3--43.2 MiB.

\textbf{FP16 failure.} FP16 returns NaN in all 700 action coordinates on 2 of
the 100 frames, both Bottle; PyTorch FP32 is finite on those frames. Replacing
any image with normalized black ($-2.1179$) makes every scene return NaN, while
mid-gray and bright inputs do not, so the trigger is numerical rather than
scene-specific. The likely cause is the ConvNeXt V2 normalizer, whose
denominator epsilon underflows to zero in FP16 and turns the ratio into 0/0.

BF16 takes 13\% longer per chunk than FP16 (7.70 versus 6.79 ms) and is finite
on all 100 frames at 0.394\% error. Relative to eager FP32, its forward pass is
17.5$\times$ faster at MAXN and 5.0$\times$ faster at 15 W (29.80 ms). We use
BF16 on the board; TF32 is the lower-error alternative at 0.0087\%.

\textbf{Power mode.} At 15 W the GPU clock is capped at 408 MHz. Eager
execution has 10\% higher end-to-end latency (141.5 to 155.9 ms), while
TensorRT forward-pass latency increases by 3.9--4.4$\times$. The BF16 engine
takes 14.2 ms end to end at MAXN, inside the 33.3 ms period of a 30 Hz loop, and
36.3 ms at 15 W, which still allows one query per 50-step chunk. At MAXN the
BF16 engine draws 11.8 W on the GPU and SoC rail against 4.3--4.8 W for eager
execution, at about 44\,$^\circ$C; these are per-rail readings.

\begin{table}[ht]
\centering
\caption{SmolVLA (450.0M) on the same AGX Orin for one 50-action chunk at batch
one, in ms. Eager rows use 20 real frames and engine rows the same five scenes.
Error is the relative RMS difference from the PyTorch FP32 chunk. Memory is the PyTorch
allocator peak for eager rows and the TensorRT device-memory plan for engines.}
\label{tab:smolvla_edge}
\footnotesize
\setlength{\tabcolsep}{2.5pt}
\begin{tabular}{lccccc}
\toprule
Path & MAXN & 15 W & ms/step & Memory (GiB) & Error (\%)\\
\midrule
PyTorch FP32 & 986.0 & 2551 & 19.72 & 1.183 & --\\
TensorRT FP32 & 343.6 & 2286.0 & 6.87 & 1.995 & 0.00006\\
TensorRT TF32 & 208.3 & 941.5 & 4.17 & 1.976 & 0.035\\
TensorRT BF16 & 113.9 & 482.9 & 2.28 & 0.726 & 1.66\\
\bottomrule
\end{tabular}
\end{table}

\textbf{SmolVLA on the board.} \Cref{tab:smolvla_edge} applies the same
protocol to SmolVLA (450.0M). Eager FP32 takes 986.0 ms per chunk at MAXN
against 141.5 ms for LiteVA, and the BF16 engines take 113.9 ms and 14.2 ms; at
15 W the two engines take 482.9 ms and 36.3 ms. TensorRT speeds up LiteVA by
10$\times$ and SmolVLA by 2.9--8.7$\times$ across precisions. At equal
precision the 450M SmolVLA is seven to eight times slower per chunk, so the
compact policy converts its parameter advantage into control headroom on the
board.

\section{Release information}

The simulated experiments use the public RoboTwin 2.0
clean dataset and its released evaluation protocol.

\end{document}